\documentclass[conference]{IEEEtran}
\IEEEoverridecommandlockouts

\usepackage{cite}
\usepackage{amsmath,amssymb,amsfonts}
\usepackage{algorithmic}
\usepackage{graphicx}
\usepackage{booktabs}
\usepackage{xcolor}
\usepackage{multirow}
\usepackage{tikz}
\usetikzlibrary{arrows.meta,positioning,calc,fit,shapes.geometric,backgrounds}
\usepackage{url}
\usepackage{hyperref}
\graphicspath{{figures/}}

\newcommand{\todo}[1]{}
\newcommand{\CODEURL}{https://github.com/danielathyssens/fpin}
\newcommand{\fpin}{\mbox{PIM+}}

\newcommand{\costv}{\textit{Cost}\textsubscript{v}}
\newcommand{\Xspace}{\mathcal{X}}
\newcommand{\Yspace}{\mathcal{Y}}
\newcommand{\Dset}{\mathcal{D}}
\newcommand{\EE}{\mathbb{E}}
\newcommand{\Rset}{\mathbb{R}}
\newcommand{\ind}{\mathbf{1}}

\newcommand{\ieeecopyrightnotice}{\begin{tikzpicture}[remember picture,overlay]
\node[anchor=south,yshift=8pt] at (current page.south) {\parbox{\textwidth}{\scriptsize \copyright~2026 IEEE. Personal use of this material is permitted. Permission from IEEE must be obtained for all other uses, in any current or future media, including reprinting/republishing this material for advertising or promotional purposes, creating new collective works, for resale or redistribution to servers or lists, or reuse of any copyrighted component of this work in other works. Accepted for publication in the 2026 IEEE International Conference on Data Mining (ICDM).}};
\end{tikzpicture}}
\begin{document}

\title{From Permutations to Plans: A Controlled Study of\\
Supervised Construction for Fleet-Constrained Vehicle Routing}

\author{\IEEEauthorblockN{Daniela Thyssens, Jonas Falkner, Tom Hanika, Lars Schmidt-Thieme}
\IEEEauthorblockA{Information Systems and Machine Learning Lab (ISMLL), University of Hildesheim, Germany\\
\{thyssens, falkner\}@ismll.de,\quad tom.hanika@uni-hildesheim.de,\quad schmidt-thieme@ismll.uni-hildesheim.de}}

\maketitle
\ieeecopyrightnotice

\begin{abstract}
Neural combinatorial optimization (NCO) is usually benchmarked on the \emph{easy} regime of vehicle
routing, minimum-distance routing under an unbounded fleet, where engineered metaheuristics are
the ceiling and learned methods, at best, match generalist heuristics. We study instead the
\emph{fleet-constrained} CVRP, where a hard bound on the number of vehicles is an
operational requirement that couples routing with an explicit customer-to-vehicle assignment. Under a
controlled evaluation that places engineered solvers, generalist neural constructors, and fleet-aware
supervised construction on a single footing, the generalist constructors \emph{collapse} on the
constraint, violating the vehicle budget on $50$--$100\%$ of tight-fleet instances, whereas
fleet-aware supervised construction stays feasible. Paired with a GPU-parallel best-of-$K$ sampling
decoder, our approach attains $0\%$ fleet violation at sub-second inference, and at a
\emph{matched} per-instance budget draws level with the state-of-the-art metaheuristic on the
operational cost \costv{}. Because the fleet size is an input the model honors rather than an
objective it minimizes, the resulting plan's operational cost is bounded and known \emph{before}
deployment, providing the predictability a logistics planner needs. A controlled analysis isolates why: with the decoder fixed, the heatmap
architecture and its normalization move \costv{} by $<2\%$, and validation likelihood fails to track the true objective, so decode- and budget-matched evaluation against
the right baselines is essential. The constrained regime, not the unbounded one, is where specialized
NCO is most valuable.
\end{abstract}


\section{Introduction}

\newcommand{\fleettruck}[3]{%
  \begin{scope}[shift={(#2,#3)}]
    \fill[#1] (0,0.05) rectangle (0.30,0.21);%
    \fill[#1] (0.30,0.05) rectangle (0.45,0.155);%
    \fill[white] (0.325,0.095) rectangle (0.41,0.15);%
    \fill[black!72] (0.085,0.03) circle (0.038);%
    \fill[black!72] (0.255,0.03) circle (0.038);
    \fill[black!72] (0.385,0.03) circle (0.038);
  \end{scope}}
\begin{figure}[t]
\centering
\definecolor{rA}{HTML}{4C72B0}\definecolor{rB}{HTML}{55A868}%
\definecolor{rC}{HTML}{DD8452}\definecolor{rD}{HTML}{C44E52}%
\resizebox{\columnwidth}{!}{%
\begin{tikzpicture}[
  font=\footnotesize,
  cust/.style={circle,fill=black!82,inner sep=0pt,minimum size=3pt},
  depotn/.style={rectangle,fill=black,inner sep=0pt,minimum size=5pt},
  rline/.style={line width=1pt,line cap=round,line join=round},
  chip/.style={draw,rounded corners=2.5pt,inner sep=3.5pt,align=center,font=\scriptsize},
  pill/.style={rounded corners=3pt,inner sep=3pt,font=\scriptsize\bfseries,align=center},
  baylabel/.style={font=\tiny,anchor=south west,text=black!55},
]
\def\clusters{a1/-1.45/0.75, a2/-1.7/0.25, a3/-1.0/1.05, b1/1.35/0.55, b2/1.55/0.0, k1/-0.15/-0.95, k2/0.6/-1.05, k3/-0.95/-0.72}

\node[anchor=west,font=\footnotesize,text width=8.7cm] at (-3.7,2.98)
  {\textbf{The fleet bound $M$ is a hard input constraint, not a quantity to minimize.} Conditioned on
   $M$, \fpin{} returns a feasible plan using at most $M$ vehicles, so the operational cost is bounded
   a priori: \costv${}\le{}$dist${}+M\,c_v$.};

\begin{scope}[shift={(0,0.9)}]
  \node[chip,fill=rD!8,draw=rD!55,anchor=east] at (-2.25,0)
    {\textbf{Generalist}\\\textbf{NCO}\\[-1pt]{\scriptsize\mdseries fleet-agnostic}};
  \coordinate (d) at (0,0);
  \foreach \n/\x/\y in \clusters {\coordinate (\n) at (\x,\y);}
  \draw[rline,rA]        (d)--(a2)--(a1)--(d);
  \draw[rline,rB]        (d)--(b1)--(b2)--(d);
  \draw[rline,rC]        (d)--(k3)--(k1)--(k2)--(d);
  \draw[rline,rD,dashed] (d)--(a3)--(d);%
  \foreach \n/\x/\y in \clusters {\node[cust] at (\n) {};}
  \node[depotn] at (d) {};
  \node[baylabel] at (2.35,0.66) {available fleet $M{=}3$};
  \draw[rounded corners=2pt,black!40] (2.35,-0.5) rectangle (3.55,0.62);
  \draw[black!15] (2.35,0.25)--(3.55,0.25);\draw[black!15] (2.35,-0.12)--(3.55,-0.12);
  \fleettruck{rA}{2.55}{0.30}\fleettruck{rB}{2.55}{-0.07}\fleettruck{rC}{2.55}{-0.44}
  \fleettruck{rD}{2.75}{-1.02}%
  \draw[line width=1.1pt,rD,line cap=round] (2.90,-0.97)--(3.08,-0.79);
  \draw[line width=1.1pt,rD,line cap=round] (3.08,-0.97)--(2.90,-0.79);
  \node[baylabel,text=rD] at (3.28,-0.95) {4th truck: no bay};
  \node[pill,fill=rD!12,text=rD!75!black] at (4.7,0.05) {exceeds fleet\\$4>M{=}3$};
\end{scope}

\draw[black!12,line width=0.6pt] (-3.7,-0.55)--(5.4,-0.55);

\begin{scope}[shift={(0,-2.25)}]
  \node[chip,fill=green!9,draw=green!50!black,anchor=east] at (-2.25,0)
    {\textbf{\fpin{} (ours)}\\[-1pt]{\scriptsize\mdseries fleet-conditioned}};
  \coordinate (d) at (0,0);
  \foreach \n/\x/\y in \clusters {\coordinate (\n) at (\x,\y);}
  \draw[rline,rA] (d)--(a2)--(a1)--(a3)--(d);%
  \draw[rline,rB] (d)--(b1)--(b2)--(d);
  \draw[rline,rC] (d)--(k3)--(k1)--(k2)--(d);
  \foreach \n/\x/\y in \clusters {\node[cust] at (\n) {};}
  \node[depotn] at (d) {};
  \node[baylabel] at (2.35,0.66) {available fleet $M{=}3$};
  \draw[rounded corners=2pt,black!40] (2.35,-0.5) rectangle (3.55,0.62);
  \draw[black!15] (2.35,0.25)--(3.55,0.25);\draw[black!15] (2.35,-0.12)--(3.55,-0.12);
  \fleettruck{rA}{2.55}{0.30}\fleettruck{rB}{2.55}{-0.07}\fleettruck{rC}{2.55}{-0.44}
  \node[pill,fill=green!12,text=green!40!black] at (4.7,0.05) {within fleet\\$\le M{=}3$};
\end{scope}
\end{tikzpicture}}
\caption{\textbf{\fpin{} treats the fleet size as a hard constraint, not a quantity to minimize.} Same instance,
fixed fleet $M{=}3$. A fleet-agnostic generalist (top) minimizes distance and opens a fourth route for
a single customer, exceeding the available fleet; \fpin{} (bottom), conditioned on $M$, serves the
same customers within three vehicles. Honoring the bound makes the operational cost predictable a
priori, $\costv\le$ dist${}+M\,c_v$. Generalist neural constructors exceed the budget on $50$--$100\%$
of tight-fleet instances. The instance shown is schematic.}
\label{fig:teaser}
\end{figure}
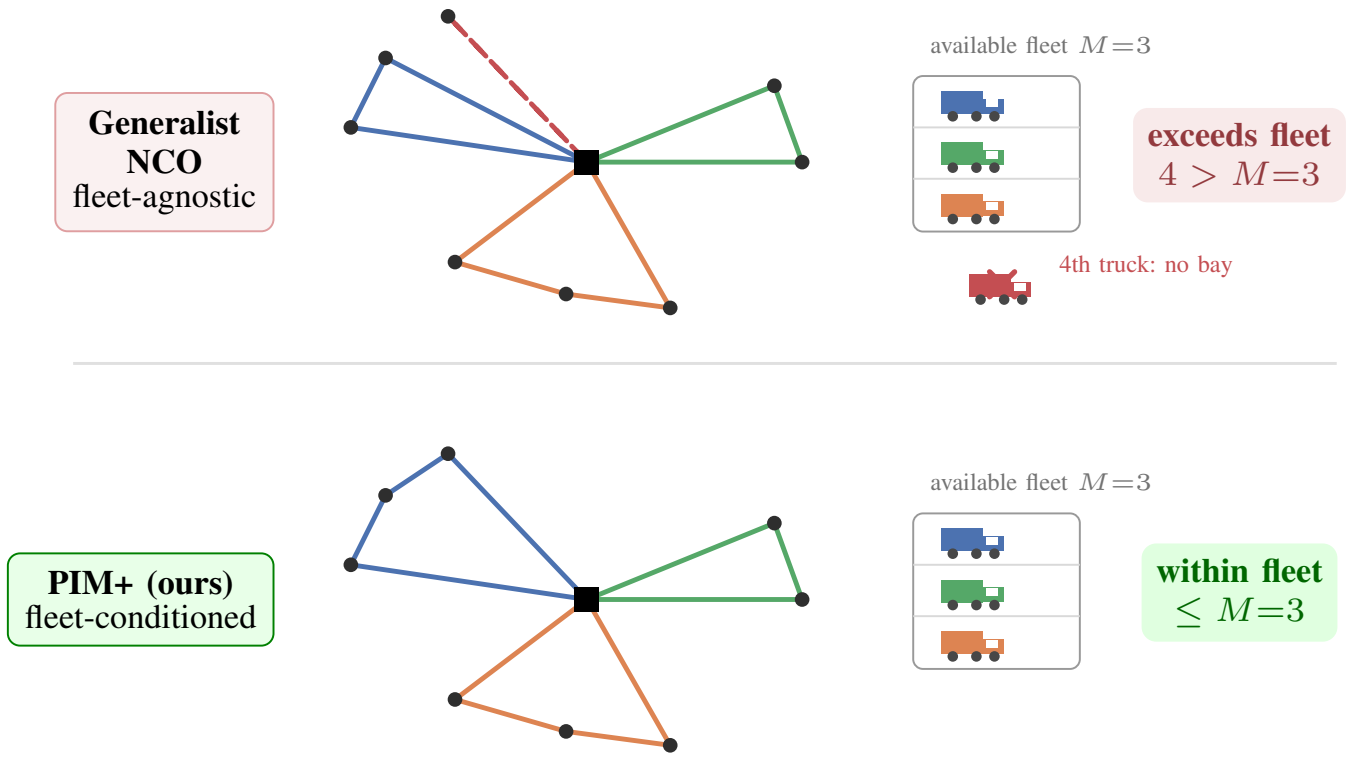

Many planning problems in logistics reduce to \emph{combinatorial optimization}: choosing, from a
finite but astronomically large set of options, the arrangement that minimizes a cost. The
Capacitated Vehicle Routing Problem (CVRP) is the operational archetype, generalizing the Travelling
Salesman Problem (TSP) to a fleet of capacity-limited vehicles that must leave a depot, jointly serve
all customers, and return, at minimum total distance. Both are
NP-hard~\cite{karp1972reducibility,lenstra1981complexity}.
For decades the strongest practical solvers have been hand-engineered metaheuristics; for the CVRP
specifically, Hybrid Genetic Search (HGS)~\cite{vidal2012hybrid,vidal2022hgs} is the de-facto
reference, and recent neural routing papers adopt HGS and the strong local-search solver
LKH~\cite{helsgaun2017extension} as the performance ceiling against which learned methods are
measured~\cite{zhou2023omni,luo2023lehd,zhou2024mvmoe,thyssens2023routingarena}.

\emph{Neural combinatorial optimization} (NCO) takes a different route: rather than searching each
instance from scratch, a model is trained across many instances from a problem distribution to learn
what good solutions look like as a function of instance structure (through reinforcement or
imitation learning) and then constructs a solution for a new instance by amortized inference.
Since pointer networks first applied sequence models to the TSP~\cite{vinyals2015pointer}, NCO for the
CVRP has been developed and evaluated almost entirely in the \emph{easy} regime: minimum-distance
routing under an \emph{unbounded} fleet, where the number of vehicles is free and no customer competes
for a scarce resource. There, learned constructors typically approach classical-solver quality while
emphasizing fast, amortized inference, and only rarely report parity. The harder, operationally common
regime (a \emph{bounded} fleet, where serving every customer within a fixed number of vehicles
couples routing with an explicit bin-packing assignment) is comparatively under-explored, even
though it is where engineered metaheuristics are most stressed and where the added structure gives
learning the most to exploit. We study this constrained regime directly.

The bounded fleet is, above all, an \emph{applied} constraint. In day-to-day logistics the number of
available vehicles and drivers is fixed well before any routing decision is made; a planner cannot, in
the short term, add a vehicle to absorb a single awkward instance, or can do so only at prohibitive
cost. A solver that minimizes distance while using one more route than the operation owns therefore
does not return an executable plan, and fleet-agnostic neural constructors are prone to exactly that.
We read this less as a defect than as an opportunity: the bounded fleet imposes structure a learning
method can model and exploit. We therefore treat \emph{fleet tightness} (how close $M$ is to the
minimum number of vehicles needed to serve an instance feasibly) as a first-class experimental axis,
sweeping it from loose to tight to chart where each method's feasibility degrades.

Learning-based CVRP solvers~\cite{kool2018attention,chen2019learning,xin2021multi} largely follow
one of two paradigms~\cite{coexpander2025}. \emph{Local construction} (autoregressive) methods build
a solution one node at a time; \emph{global prediction} (non-autoregressive, or ``heatmap'') methods
predict, in a single forward pass, a probability distribution over graph edges and then decode it
into a tour with a lightweight search. Both paradigms are typically developed for distance
minimization under an unbounded fleet, so the implicit bin-packing of customers onto a fixed set of
resources is rarely modeled explicitly. A further imbalance is that the most prominent heatmap
solvers, including the strongest diffusion-based models~\cite{sun2023difusco,li2023t2t}, are
demonstrated almost exclusively on the TSP and have no capacitated, fleet-constrained instantiation
(Sec.~\ref{sec:related-work}). One of our findings is that this is a gap in the literature, not a
limitation of the approach: a distribution over graph edges can be learned just as well for a highly
constrained, fleet-bounded routing problem.

We study the \emph{Fleet-Constrained CVRP} (FC-CVRP): the CVRP with a hard \emph{a-priori} bound $M$
on the number of vehicles, scored by an objective that combines routing distance with a per-vehicle
cost. Here the assignment of customers to vehicles is as decisive as the routing order. A natural fit
is \emph{supervised one-shot construction}: learn a direct mapping from an instance to a complete,
fleet-conditioned routing representation, from which a feasible plan is decoded. The idea was
introduced for the multiple Travelling Salesman Problem~\cite{kaempfer2018learning} and adapted to a
supervised, permutation-invariant CVRP formulation by Thyssens et al.~\cite{thyssens2022supervised},
which we refer to as PIM hereafter. We build on PIM directly: we reproduce and benchmark against it as
our principal baseline, and modernize its architecture while retaining its supervised,
permutation-invariant formulation. Three things separate \fpin{} from PIM: an edge-aware
graph-attention encoder with a vehicle-conditioned edge head; a vehicle-count auxiliary that makes
the encoder fleet-aware before any decoding, cutting construction-time violation from $9.8\%$ to
$0.4\%$; and a GPU-parallel best-of-$K$ sampler over the per-vehicle adjacency that drives violation
to $0\%$ at sub-second inference. That the first is the \emph{least} consequential for routing cost
is itself one of our findings, and is why we report an architecture-versus-decoder decomposition
rather than a single end-to-end number.

Concretely, we (i) upgrade PIM into \fpin{}, keeping its supervised, permutation-invariant backbone
intact while modernizing the encoder (graph attention with richer graph/vehicle encodings), the output
normalization, and the decoding, which conditions a per-vehicle stochastic adjacency tensor
$\hat{\mathbf{Y}}$ on the fleet budget $M$; and (ii) evaluate \fpin{} and its variants, alongside the
reproduced PIM baseline, against classical solvers and modern NCO under a
single cost/feasibility metric and, crucially, a single per-instance time budget. This controlled
setup surfaces an effect that, while resonant with the heavy-decoder findings of autoregressive
NCO~\cite{luo2023lehd}, has, to our knowledge, not been characterized for supervised \emph{heatmap}
construction on a constrained VRP: \emph{with decoding held fixed, the heatmap architecture barely
moves routing cost}, while the usual proxy for model selection (validation likelihood) points the
wrong way. It also surfaces the practical result: with an efficient sampling decoder, \fpin{} becomes
competitive with HGS and OR-Tools on \costv{} once methods are held to a \emph{comparable per-instance
budget}, a budget-matched comparison the NCO literature largely leaves underexplored, typically
reporting neural inference against open-ended solver
budgets~\cite{luo2023lehd,thyssens2023routingarena,accorsi2022guidelines}.

\paragraph{Contributions}
\begin{itemize}
\item \textbf{A regime where NCO can specialize.} We frame the fleet-bounded CVRP as the setting in
which learned routing has the most to offer. Generalist neural constructors (AM, POMO, PARCO, BQ,
DeepACO, GLOP) carry no notion of a vehicle budget and exceed it on $50$--$100\%$ of tight-fleet
instances, not by failing at their objective but because that objective never encoded the constraint.
That gap is the opportunity: a fleet-aware supervised constructor stays feasible and, at a
\emph{matched} per-instance budget, is competitive on operational cost with state-of-the-art
metaheuristics from the operations-research literature.
\item \textbf{\fpin{}: an upgraded supervised constructor with a feasibility-restoring decoder.} We
modernize PIM~\cite{thyssens2022supervised}, to our knowledge the only neural method targeting an
\emph{a-priori} bounded fleet, with a graph-attention encoder, a vehicle-conditioned head, and a
GPU-parallel best-of-$K$ sampling decoder that drives fleet violations to $0\%$, retaining its
supervised, permutation-invariant backbone.
\item \textbf{A controlled, decode- and budget-matched study, swept along fleet tightness.} Comparing
classical solvers, generalist NCO, and supervised construction under one
cost/feasibility metric and one per-instance budget, we report two findings: with the decoder held fixed
the heatmap architecture moves \costv{} by $<2\%$, and validation likelihood does not track decoded \costv{} (the best-likelihood variant is the worst on cost). In our experiments, likelihood is therefore an
unreliable model-selection criterion, which motivates the decode- and budget-matched evaluation we adopt.
\end{itemize}

\section{Related Work}\label{sec:related-work}
\paragraph{Two paradigms of neural construction}
Neural routing solvers are commonly grouped into two paradigms~\cite{coexpander2025}. \emph{Local
construction} (LC), or autoregressive, methods cast solving as a sequential decision process and
build a tour one node at a time, from Pointer Networks~\cite{vinyals2015pointer} and the
Attention Model~\cite{kool2018attention} to symmetry- and generalization-oriented refinements such
as POMO~\cite{kwon2020pomo}, BQ-NCO~\cite{drakulic2023bqnco}, and the RL4CO
benchmark~\cite{berto2023rl4co}. \emph{Global prediction} (GP), or non-autoregressive ``heatmap'',
methods instead predict in a single forward pass a probability distribution over graph edges (or
nodes) and decode it into a solution with a lightweight search~\cite{joshi2019efficient,
fu2021generalize,qiu2022dimes,sun2023difusco,li2023t2t,sanokowski2024diffuco}. Our model is a
\emph{supervised GP method}. Notably, the most prominent GP solvers, including the strongest
diffusion-based models~\cite{sun2023difusco,li2023t2t}, are demonstrated almost exclusively on
the TSP and on graph problems such as maximum independent set, and have no capacitated, multi-route,
fleet-constrained instantiation. Adapting them is not a matter of retraining: their denoising process acts on a single
$n\times n$ adjacency whose target is one Hamiltonian cycle, and both the noise schedule and the
decoder presuppose that a valid solution \emph{is} one connected tour. FC-CVRP instead requires an
$M\times n\times n$ tensor whose feasible set is a capacity-respecting partition of customers into at
most $M$ depot-anchored cycles, so target, corruption process, and decoder would each have to be
redefined. We treat that as future work rather than a baseline we could report fairly, and compare
instead against the heatmap-guided solvers that \emph{do} have capacitated instantiations (DeepACO,
GLOP). We show that the central GP premise, that a useful distribution
over graph edges can be learned end-to-end, carries over to the highly constrained FC-CVRP, where
the learned tensor must additionally encode a feasible customer-to-vehicle assignment.

\paragraph{Decoding heatmaps}
A predicted distribution is turned into a discrete solution by a separate decoder, and the choice of
decoder is itself a well-studied design axis: greedy and stochastic \emph{sampling} rollouts (used
extensively by AM~\cite{kool2018attention} and POMO~\cite{kwon2020pomo}), beam
search~\cite{joshi2019efficient}, Monte-Carlo tree search~\cite{fu2021generalize,sun2023difusco},
and ant-colony or partition-and-construct sampling~\cite{ye2023deepaco,ye2024glop}. Best-of-$K$
sampling is therefore an established, not a novel, mechanism; our use of it is an efficient,
GPU-parallel adaptation to the per-vehicle adjacency heatmap of the fleet-constrained CVRP.

\paragraph{Supervised, permutation-invariant construction for bounded fleets}
Permutation-invariant pooling for set-structured routing was introduced for the
mTSP~\cite{kaempfer2018learning}; \cite{thyssens2022supervised} adapted it to a supervised CVRP
formulation (PIM) that predicts a per-vehicle adjacency tensor and, distinctively, respects an
a-priori bounded fleet. Explicit hard bounds on vehicle \emph{cardinality} remain rare in NCO:
generalist solvers assume an unbounded fleet, while heterogeneous-fleet and min-max
formulations~\cite{li2022hcvrp} and parallel multi-agent solvers such as PARCO~\cite{berto2025parco}
model multiple or heterogeneous agents without imposing a fixed upper bound on their number.
Methods targeting cross-size and cross-distribution generalization, such as
Omni-VRP~\cite{zhou2023omni}, address an axis orthogonal to ours: they improve the transfer of an
\emph{unbounded-fleet} constructor across instance scales and distributions, but impose no hard
vehicle-count bound and so do not target the fleet-constrained regime. The
per-vehicle-cost objective traces to the fleet-size-and-mix VRP~\cite{golden1984fleet}, but with
unrestricted availability. We adopt PIM as our primary supervised baseline, upgrade it, and position
our work explicitly relative to it; we claim no priority over it.

\paragraph{Classical solvers and fair evaluation}
For the CVRP, Hybrid Genetic Search (HGS)~\cite{vidal2012hybrid,vidal2022hgs} is the de-facto state-of-the-art
metaheuristic and the standard ceiling in recent neural routing
work~\cite{zhou2023omni,zhou2024mvmoe,thyssens2023routingarena}; LKH~\cite{helsgaun2017extension} is a strong
local-search alternative, and OR-Tools~\cite{ortools} is a widely used constraint-programming
routing solver that, notably, accepts a fixed vehicle count and is therefore directly applicable to
FC-CVRP. A recurring methodological concern is that NCO runtime comparisons are often made at
mismatched budgets, reporting batched GPU throughput against per-instance solver time, or letting
classical solvers run for minutes to hours~\cite{luo2023lehd,thyssens2023routingarena,accorsi2022guidelines}.
Because HGS is near-optimal even at very short budgets, we evaluate all methods at a matched
per-instance time budget, following the fair-evaluation protocol advocated for neural routing
solvers~\cite{thyssens2023routingarena}.

\section{Problem Formulation}\label{sec:problem}

\paragraph{The Fleet-Constrained CVRP}
An FC-CVRP instance is defined on a complete graph over a depot (index $0$) and $N$ customers. Each
customer $i\in\{1,\dots,N\}$ has a demand $q_i$ and must be served exactly once; a homogeneous fleet
of at most $M$ vehicles, each of capacity $Q$, departs from and returns to the depot. Writing
$d_{ij}$ for the Euclidean distance between nodes $i$ and $j$, a feasible solution partitions the
customers into at most $M$ capacity-respecting routes that jointly serve all of them. The defining
feature of the \emph{fleet-constrained} variant is the hard cardinality bound $k\le M$ on the number
of routes used, which is precisely the constraint that general distance-minimizing formulations omit.

This bound is not a modelling convenience but a first-order operational reality: in applied logistics
the fleet is fixed in the short term (vehicles and drivers cannot be conjured to serve a daily plan),
so a router that may silently allocate an extra vehicle does not return a deployable plan. Under
an \emph{unbounded} fleet every instance is trivially feasible, which is why the constraint is usually
dropped; once $M$ is fixed, feasibility couples routing with an explicit customer-to-vehicle
\emph{assignment} (a bin-packing of demands onto $M$ capacitated resources), and the assignment is as
decisive as the routing order.

\paragraph{Objective}
Following the fleet-size-and-mix literature~\cite{golden1984fleet}, we evaluate solutions by an
operational cost that prices both distance and vehicle use,
\begin{equation}
\label{eq:costv}
\costv \;=\; \underbrace{\sum_{k,i,j} d_{ij}\,\mathbf{Y}_{k,i,j}}_{\text{routing cost}}
\;+\; c_v \sum_{k=1}^{M} \ind\!\big(\mathbf{Y}_{k,0,0}=0\big),
\end{equation}
where $c_v$ is the fixed cost incurred per vehicle \emph{used}; vehicle $k$ is used iff it leaves the
depot, encoded by $\mathbf{Y}_{k,0,0}=0$ (an idle vehicle is parked at the depot, $\mathbf{Y}_{k,0,0}=1$).
A solution is \emph{feasible} when every customer is served exactly once, no route exceeds $Q$, and
at most $M$ vehicles are used. We report \costv{} together with the \emph{fleet-violation rate} (the
fraction of instances using more than $M$ vehicles), which makes explicit whether a method respects
the operational bound rather than merely approximating it.

\paragraph{The VRP as a supervised learning problem}
We cast construction as supervised learning over complete plans, following~\cite{thyssens2022supervised}.
An instance is the set of entities $X=\big(\mathbf{x}^{\text{dep}};\,\mathbf{x}^{\text{cus}}_{1:N};\,
\mathbf{x}^{\text{veh}}_{1:M}\big)$, where the depot, each customer, and each vehicle carry feature
vectors (coordinates and depot centrality; coordinates and normalized demand $q_i/Q$; capacity and the
load to be distributed, respectively). A near-optimal reference plan is encoded as a binary adjacency
tensor $\mathbf{Y}\in\{0,1\}^{M\times n\times n}$ ($n=N{+}1$), with $\mathbf{Y}_{k,i,j}=1$ iff vehicle
$k$ travels $i\!\to\!j$. Given samples $\Dset\in(\Xspace\times\Yspace)^{*}$ from an unknown
distribution $p$ over instance--plan pairs and a loss $\ell:\Yspace\times\Yspace\to\Rset$, we seek a
model $\hat{y}:\Xspace\to\Yspace$ minimizing the expected loss,
\begin{equation}
\label{eq:sl}
\min_{\hat y}\; \EE_{(X,\mathbf{Y})\sim p}\;\ell\big(\mathbf{Y},\,\hat y(X)\big).
\end{equation}
For an instance $X$ the model emits a per-vehicle \emph{stochastic} adjacency tensor
$\hat{\mathbf{Y}}\in[0,1]^{M\times n\times n}$, a distribution over graph edges conditioned on the
fleet budget $M$, which a decoder converts into a feasible plan. Reference plans $\mathbf{Y}$ are
produced by HGS~\cite{vidal2012hybrid}; the model is trained to match them under a permutation-invariant
loss over vehicle orderings, so that arbitrary relabelings of exchangeable vehicles are not penalized.

\section{Supervised Construction Models}\label{sec:models}
\begin{figure*}[t]
\centering
\resizebox{\textwidth}{!}{%
\begin{tikzpicture}[x=1.08cm,y=1cm,>=Latex,font=\small]
\tikzset{
  mainpanel/.style={draw, rounded corners=8pt, fill=gray!6},
  block/.style={draw, rounded corners=6pt, fill=blue!5},
  subblock/.style={draw, rounded corners=5pt, fill=white, align=center},
  dashedbox/.style={draw, dashed, rounded corners=4pt},
  lbl/.style={font=\scriptsize\bfseries},
  small/.style={font=\scriptsize},
  routeNode/.style={circle, draw, fill=gray!15, inner sep=1.4pt},
  depotNode/.style={circle, draw, fill=blue!35, inner sep=1.6pt},
  vehBox/.style={draw, rectangle, fill=green!25, minimum width=0.55cm, minimum height=0.22cm},
  embbarG/.style={draw, rounded corners=1pt, fill=blue!35, minimum width=0.08cm, minimum height=0.42cm},
  embbarV/.style={draw, rounded corners=1pt, fill=green!45, minimum width=0.08cm, minimum height=0.42cm},
  heatcell/.style={draw, minimum width=0.18cm, minimum height=0.18cm},
  flow/.style={->, thick},
  flowG/.style={->, thick, draw=blue!65},
  flowV/.style={->, thick, draw=green!50!black},
  flowP/.style={->, thick, draw=purple!70!black},
  tag/.style={font=\scriptsize, fill=white, inner sep=1pt}
}

\node[mainpanel, minimum width=18.4cm, minimum height=4.5cm] (topPanel) at (9.2,-1.9) {};

\node[lbl] at (3.0,-0.10) {Graph Input};

\begin{scope}[yshift=-0.25cm]%
\node[depotNode, label=above:{Depot $\mathbf{x}^{c}_{0}$}] (depot) at (3.15,-1.20) {};
\node[routeNode, label=left:{\scriptsize $\mathbf{x}^{c}_{3}$}] (c3) at (2.45,-1.55) {};
\node[routeNode, label=below:{\scriptsize $\mathbf{x}^{c}_{2}$}] (c2) at (2.90,-2.35) {};
\node[routeNode, label=right:{\scriptsize $\mathbf{x}^{c}_{1}$}] (c1) at (3.75,-1.90) {};
\node[routeNode, label=right:{\scriptsize $\mathbf{x}^{c}_{6}$}] (c6) at (3.9,-1.35) {};
\node[routeNode, label=right:{\scriptsize $\mathbf{x}^{c}_{4}$}] (c4) at (1.50,-0.79) {};
\node[routeNode, label=right:{\scriptsize $\mathbf{x}^{c}_{5}$}] (c5) at (3.65,-0.55) {};
\node[routeNode, label=right:{\scriptsize $\mathbf{x}^{c}_{N-1}$}] (cN) at (3.25,-2.45) {};
\end{scope}

\node[lbl] at (5.25,-0.10) {Fleet Input};

\node[vehBox, label=right:{\scriptsize $\mathbf{x}^{v}_{1}$}] (v1) at (5.2,-1.05) {};
\node[vehBox, label=right:{\scriptsize $\mathbf{x}^{v}_{2}$}] (v2) at (5.2,-1.45) {};
\node at (5.2,-1.68) {$\vdots$};
\node[vehBox, label=right:{\scriptsize $\mathbf{x}^{v}_{M}$}] (vM) at (5.2,-2.18) {};

\node[lbl] at (9.2,-0.10) {Latent Cross-Attention Pooling};

\begin{scope}[shift={(9.3,-2.0)}, scale=1.2, transform shape]
    \node[depotNode, scale=0.8] (poolDepot) at (0, 0.7) {};
    \node[small, above=2pt] at (poolDepot.north) {Depot};

    \foreach \a/\x/\y in {1/-0.8/-0.4, 2/-1.2/-0.8, 3/-0.6/-1.0} {
        \node[routeNode, scale=0.7] (cSet\a) at (\x,\y) {};
    }
    \node[small, below=2pt] at (-0.9,-1.0) {Customers};

    \foreach \a/\x/\y in {1/0.8/-0.4, 2/1.2/-0.8, 3/0.6/-1.0} {
        \node[vehBox, scale=0.5] (vSet\a) at (\x,\y) {};
    }
    \node[small, below=2pt] at (0.9,-1.0) {Vehicles};

    \foreach \a in {1,2,3} {
        \foreach \b in {1,2,3} {
            \draw[purple!40, line width=0.45pt] (cSet\a) -- (vSet\b);
        }
    }
    \foreach \a in {1,2,3} { \draw[blue!55, line width=0.7pt] (poolDepot) -- (cSet\a); }
    \foreach \a in {1,2,3} { \draw[green!60!black, line width=0.7pt] (poolDepot) -- (vSet\a); }
    \node[depotNode, scale=0.8] at (poolDepot) {};
    \foreach \a/\x/\y in {1/-0.8/-0.4, 2/-1.2/-0.8, 3/-0.6/-1.0} {\node[routeNode, scale=0.7] at (\x,\y) {};}
    \foreach \a/\x/\y in {1/0.8/-0.4, 2/1.2/-0.8, 3/0.6/-1.0} {\node[vehBox, scale=0.5] at (\x,\y) {};}

    \node[draw, fill=white, rounded corners=2pt, inner sep=2pt, font=\tiny\itshape] at (0,-0.35) {All-to-All};
\end{scope}

\node[lbl, align=center] at (14.7,-0.10) {Fleet-Constrained Tour Construction\\[1pt]{\scriptsize\textcolor{orange!75!black}{[\,\fpin{} solution construction\,]}}};

\def\tourshiftx{11.6}
\def\tourshifty{-0.6}

 \node[depotNode, label=above:{Depot }] (depot) at (2.8+\tourshiftx,-1.0+\tourshifty) {};
\node[routeNode, label=left:{\scriptsize $\mathbf{x}^{c}_{3}$}] (c3) at (2.45+\tourshiftx,-1.55+\tourshifty) {};
\node[routeNode, label=below:{\scriptsize $\mathbf{x}^{c}_{2}$}] (c2) at (2.90+\tourshiftx,-2.35+\tourshifty) {};
\node[routeNode, label=right:{\scriptsize $\mathbf{x}^{c}_{1}$}] (c1) at (3.75+\tourshiftx,-1.90+\tourshifty) {};
\node[routeNode, label=right:{\scriptsize $\mathbf{x}^{c}_{6}$}] (c6) at (3.9+\tourshiftx,-1.35+\tourshifty) {};
\node[routeNode, label=right:{\scriptsize $\mathbf{x}^{c}_{4}$}] (c4) at (1.50+\tourshiftx,-0.79+\tourshifty) {};
\node[routeNode, label=right:{\scriptsize $\mathbf{x}^{c}_{5}$}] (c5) at (3.65+\tourshiftx,-0.55+\tourshifty) {};
\node[routeNode, label=right:{\scriptsize $\mathbf{x}^{c}_{N-1}$}] (cN) at (3.25+\tourshiftx,-2.45+\tourshifty) {};

\draw[thick] (depot) -- (c3) -- (c4) -- (depot);
\draw[thick] (depot) -- (c2) -- (cN) -- (c1) -- (depot);
\draw[thick] (depot) -- (c6) -- (c5) -- (depot);
\node[small] at ({3.05+\tourshiftx},{-3.18+\tourshifty}) {$\{r_1,\ldots,r_{\le M}\}$};

\draw[->, thick, gray!50] (6.05,-1.55) -- (7.45,-1.55);
\draw[->, thick, gray!50] (10.95,-1.55) -- (12.75,-1.55);

\begin{scope}[yshift=0.8cm]
\node[mainpanel, minimum width=18.4cm, minimum height=6.6cm] (botPanel) at (9.2,-8.4) {};

\draw[flow] (2.50,-3.18) -- (2.50,-5.10);

\draw[flow] (5.05,-3.18) -- (5.05,-5.10);
\node[block, draw=orange!85!black, line width=1.2pt, minimum width=5.5cm, minimum height=5.3cm,
  label=above:{\textbf{Encoder}~{\scriptsize\textcolor{orange!75!black}{[\,upgraded in \fpin{}\,]}}}] (enc) at (3.8,-8.4) {};

\node[subblock, fill=blue!10, minimum width=2.50cm, minimum height=3.35cm] (gnn) at ($(enc.center)+(-1.35,0)$) {};
\node[subblock, fill=green!10, minimum width=2.50cm, minimum height=3.35cm] (fleet) at ($(enc.center)+(1.35,0)$) {};

\node[lbl] at ($(gnn.north)+(0,-0.28)$) {Graph Encoder};
\node[small, align=center] at ($(gnn.center)+(0,1.00)$) {edge-aware \\graph attention};

\def\gx{0.10}
\node[routeNode, inner sep=1.05pt] at ($(gnn.west)+(0.38+\gx,-0.15)$) {};
\node[routeNode, inner sep=1.05pt] at ($(gnn.west)+(0.38+\gx,-0.29)$) {};
\node[routeNode, inner sep=1.05pt] at ($(gnn.west)+(0.38+\gx,-0.43)$) {};
\draw[flowG] ($(gnn.west)+(0.52+\gx,-0.29)$) -- ($(gnn.west)+(0.82+\gx,-0.29)$);
\foreach \dx in {0.95,1.08,1.21,1.34,1.47}{
  \node[embbarG] at ($(gnn.west)+(\dx+\gx,-0.31)$) {};
}
\node[small, align=center] (gEmbLbl) at ($(gnn.center)+(0,-1.05)$) {$h^{(0)}_{c_0}$, $h^{(0)}_{c}$};

\node[lbl] at ($(fleet.north)+(0,-0.28)$) {Fleet Encoder};
\node[small, align=center] at ($(fleet.center)+(0,1.00)$) {ID emb $+$ features};

\def\fx{0.10}
\node[vehBox, minimum width=0.18cm, minimum height=0.13cm] at ($(fleet.west)+(0.48+\fx,-0.08)$) {};
\node[vehBox, minimum width=0.18cm, minimum height=0.13cm] at ($(fleet.west)+(0.48+\fx,-0.22)$) {};
\node[vehBox, minimum width=0.18cm, minimum height=0.13cm] at ($(fleet.west)+(0.48+\fx,-0.36)$) {};
\draw[flowV] ($(fleet.west)+(0.66+\fx,-0.21)$) -- ($(fleet.west)+(1.08+\fx,-0.21)$);
\foreach \dx in {1.18,1.31,1.44,1.57,1.70}{
  \node[embbarV] at ($(fleet.west)+(\dx+\fx,-0.21)$) {};
}
\node[small] (vEmbLbl) at ($(fleet.center)+(0,-1.05)$) {$h^{(0)}_{v}$};

\node[block, minimum width=5.4cm, minimum height=5.3cm,
  label=above:{\textbf{Permutation-Invariant Net}~{\scriptsize\textcolor{blue!60!black}{[\,PIM backbone\,]}}}] (fuse) at (9.4,-8.4) {};
\node[dashedbox, minimum width=3.95cm, minimum height=4.45cm] (fstack) at (9.3,-8.4) {};
\node[small] at ($(fstack.north east)+(0.06,0.1)$) {$\times L$};

\node[subblock, fill=gray!10, minimum width=3.25cm, minimum height=0.66cm] (attnpool) at ($(fstack.center)+(0,1.60)$) {Cross-Entity Attn Pool};
\node[subblock, fill=gray!10, minimum width=3.25cm, minimum height=0.66cm] (resln1) at ($(fstack.center)+(0,0.55)$) {Residual $+$ LN};
\node[subblock, fill=gray!10, minimum width=3.25cm, minimum height=0.66cm] (ffn) at ($(fstack.center)+(0,-0.50)$) {Shared FFN};
\node[subblock, fill=gray!10, minimum width=3.25cm, minimum height=0.66cm] (resln2) at ($(fstack.center)+(0,-1.55)$) {Residual $+$ LN};

\draw[flow] (attnpool.south) -- (resln1.north);
\draw[flow] (resln1.south) -- (ffn.north);
\draw[flow] (ffn.south) -- (resln2.north);

\node[block, draw=orange!85!black, line width=1.2pt, minimum width=4.9cm, minimum height=5.3cm,
  label=above:{\textbf{Decoder}~{\scriptsize\textcolor{orange!75!black}{[\,\fpin{}: softassign head $+$ sampling\,]}}}] (dec) at (14.8,-8.4) {};

\node[subblock, fill=purple!8, minimum width=3.35cm, minimum height=0.78cm] (vhattn) at ($(dec.center)+(0,2.10)$) {Vehicle$\rightarrow$Node MHA};
\node[small] at ($(vhattn.south)+(-0.5,-0.3)$) {$h^{(L)}_{v,\mathrm{cond}}$};

\node[lbl] at ($(dec.center)+(0,0.45)$) {Edge-Scoring Head};
\node[small, align=center] at ($(dec.center)+(0,-0.15)$)
{$z_{k,ij}=\mathbf{w}^{\!\top}\mathrm{MLP}([g_k,h_i,h_j,d_{ij}])\,e^{-\tau}$\\[1pt]
$\hat{\mathbf Y}_{k}=\mathcal{N}(z_k),\ \mathcal{N}\!\in\!\{\text{softassign},\text{softmax}\}$};

\begin{scope}[shift={($(dec.center)+(-0.42,-1.02)$)}, scale=1.28]
  \foreach \r in {0,1,2,3} {
    \foreach \c in {0,1,2,3} {
      \node[heatcell, fill=purple!10] at (0.18*\c,-0.18*\r) {};
    }
  }
  \node[heatcell, fill=purple!55] at (0.18*0,0) {};
  \node[heatcell, fill=purple!30] at (0.18*2,-0.18*1) {};
  \node[heatcell, fill=purple!40] at (0.18*1,-0.18*3) {};
\end{scope}
\node[small,align=center] at ($(dec.center)+(0,-2.18)$)
  {$\hat{\mathbf Y}\in[0,1]^{M\times N\times N}$\\[1pt]
   {\scriptsize decode: repair (PIM)\,/\,sampling (\fpin{})}};

\draw[flowP, line width=1.0pt] (vhattn.south) -- ($(dec.center)+(0,0.72)$);
\draw[flowP, line width=1.0pt] ($(dec.center)+(0,-0.52)$) -- ($(dec.center)+(0,-0.88)$);

\coordinate (gArrowStart) at (gEmbLbl.south);
\coordinate (vArrowStart) at (vEmbLbl.south);

\coordinate (gArrowDrop) at ($(gArrowStart)+(0.18,-0.80)$);
\coordinate (vArrowDrop) at ($(vArrowStart)+(0.18,-0.30)$);

\coordinate (gArrowIn) at ($(fstack.west |- gArrowDrop)$);
\coordinate (vArrowIn) at ($(fstack.west |- vArrowDrop)$);

\draw[flowG] (gArrowStart) -- (gArrowDrop) -- (gArrowIn);
\draw[flowV] (vArrowStart) -- (vArrowDrop) -- (vArrowIn);

\draw[flow] (6.25,-11.22) -- (7.25,-11.22)
  node[midway, below=2pt] {\textbf{Feature Pooling}};

\node[small] (pinOutV) at ($(fstack.east)+(0.45,0.78)$) {$h^{(L)}_{v}$};

\node[small, align=left] (pinOutC) at ($(fstack.east)+(0.45,-0.35)$) {%
  $h^{(L)}_{c_0}$\\[-0.3pt]$h^{(L)}_{c}$};

\coordinate (vStart) at ($(pinOutV.east)+(0.03,0)$);
\coordinate (cStart) at ($(pinOutC.east)+(0.03,0)$);

\coordinate (vHub) at ($(vStart)+(0.38,0)$);
\coordinate (cHub) at ($(cStart)+(0.38,0)$);

\coordinate (vIn) at (vhattn.west);
\coordinate (cIn) at ($(dec.west)+(0.5,0.25)$);

\coordinate (vTurn) at ($(vHub |- vIn)$);
\coordinate (cTurn) at ($(cHub |- cIn)$);

\draw[flow] (vStart) -- (vHub) -- (vTurn) -- (vIn);
\draw[flow] (cStart) -- (cHub) -- (cTurn) -- (cIn);

\draw[flow] (11.75,-11.20) -- (12.65,-11.20)
  node[midway, below=2pt] {\textbf{Stochastic Adjacency Tensor}};

\coordinate (Yout) at ($(dec.east)+(0.45,0.0)$);

\draw[flowP] (dec.east) -- (Yout) |- (15.9,-1.5)
  node[pos=0.10, above, yshift=3pt, tag] {$\hat{\mathbf Y}$};
\end{scope}
\end{tikzpicture}%
}
\caption{
\textbf{Architecture: the PIM backbone~\cite{thyssens2022supervised} and our upgrade \fpin{}.}
Both share the supervised, permutation-invariant backbone (lower panel, \emph{Permutation-Invariant Net})
and the per-vehicle stochastic adjacency output $\hat{\mathbf Y}\in[0,1]^{M\times N\times N}$ inherited
from PIM. \fpin{} keeps these and upgrades the two components outlined in orange: the \emph{encoder}
(edge-aware graph attention replacing PIM's weighted pooling, with richer graph/vehicle encodings) and the
\emph{solution construction} (a vehicle-conditioned edge-scoring head feeding a \emph{shared} decoder:
transition-and-repair, assignment, or best-of-$K$ sampling, applied identically to every method, so the
comparison is decode-matched). Upper panel: set input and fleet-constrained construction; lower panel:
encoder\,$\to$\,permutation-invariant body\,$\to$\,decoder.
}
\label{fig:fpin_architecture}
\end{figure*}
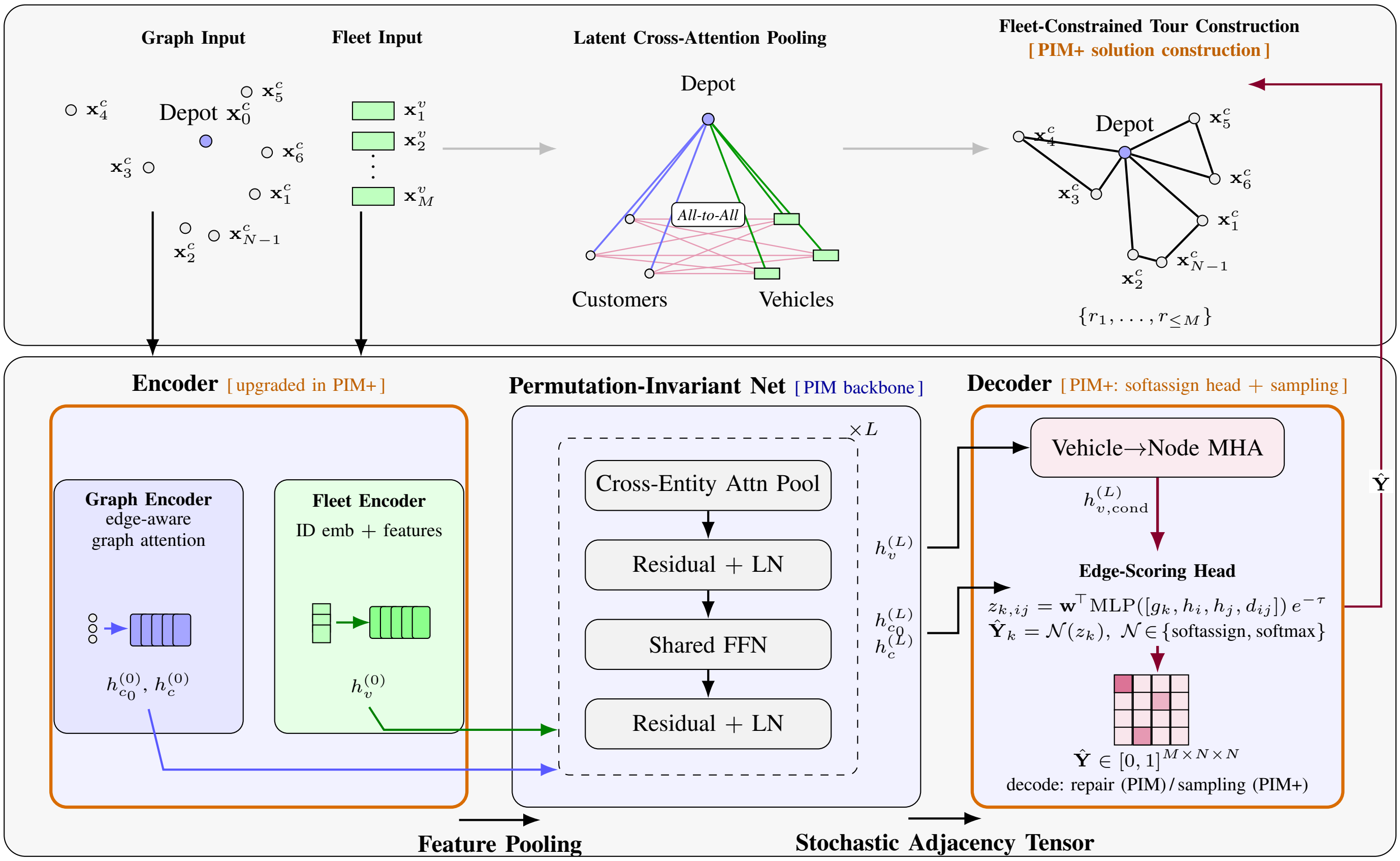

Our models are not a new architecture but an \emph{upgrade} of the PIM
model~\cite{thyssens2022supervised}: all variants retain its supervised, permutation-invariant
backbone and its per-vehicle adjacency-tensor output, sharing one encoder--head--decoder template
(Fig.~\ref{fig:fpin_architecture}) and differing only in the encoder, the head's normalization, and
the decoder. Holding the decoder fixed lets us isolate architectural effects (Sec.~\ref{sec:analysis}).

\paragraph{PIM (baseline)~\cite{thyssens2022supervised}}
The original model: a permutation-invariant pooling encoder with distance/demand-weighted
aggregation and a bilinear vehicle--edge scoring head, normalized by a single softmax over all
$n\times n$ edges per vehicle. We reproduce the original model and confirm metric parity
with the published results, benchmarking against PIM directly throughout.

\paragraph{\fpin{} (the upgrade)}
\fpin{} replaces PIM's permutation-invariant pooling encoder with an edge-aware graph-attention
encoder, yielding node embeddings $h_0,\dots,h_N\in\mathbb{R}^{d}$, and PIM's vehicle-agnostic head
with a \emph{vehicle-conditioned} one. For vehicle $k$ (with conditioned embedding
$g_k\in\mathbb{R}^{d}$ from a vehicle$\to$node attention) and edge $(i,j)$, the raw transition
logit is
\begin{equation}
\label{eq:edgelogit}
z_{k,ij} \;=\; \mathbf{w}^{\top}\,\mathrm{MLP}\!\big([\,g_k,\,h_i,\,h_j,\,d_{ij}\,]\big)\,e^{-\tau},
\end{equation}
with a learnable temperature $\tau$ and self-loops masked ($z_{k,ii}=-\infty$ for $i>0$). A
normalization $\mathcal{N}$ maps the logits to the per-vehicle stochastic adjacency
$\hat{\mathbf{Y}}_{k,\cdot\cdot}\in[0,1]^{n\times n}$; we study two: a \emph{global-edge softmax}
(one softmax over all $n^{2}$ edges per vehicle, PIM's committed normalization) and a
\emph{softassign} projection, an $L$-step Sinkhorn-style row/column normalization driving each
vehicle's matrix toward the routing-flow constraints (each customer entered and left once; each used
vehicle leaves and returns to the depot). Softassign was introduced for the mTSP~\cite{kaempfer2018learning}
but found redundant in PIM's CVRP model; \fpin{} is an instance of the same supervised construction
approach, not a new paradigm.

\paragraph{Training objective and variants}
All variants imitate near-optimal HGS reference plans $\mathbf{Y}$ under the permutation-invariant
construction loss $\ell(\mathbf{Y},\hat{\mathbf{Y}})$ of Eq.~\eqref{eq:sl}, invariant to relabelings
of the exchangeable vehicles. We study two controlled configurations that share the attention
encoder, the vehicle-conditioned head, and the shared decoder, differing only in the objective:
\textbf{AB} (log-domain softassign, $\ell$ only) and \textbf{AC} (softassign $+$ a vehicle-count
auxiliary). Both share the edge-aware graph-attention encoder, the vehicle-conditioned edge head of
Eq.~\eqref{eq:edgelogit}, and the shared decoder, and differ only in that AB normalizes in the
log domain while AC adds the vehicle-count auxiliary at weight $\lambda_{\mathrm{cnt}}{=}0.1$; PIM,
by contrast, pairs a pooling encoder and a vehicle-agnostic head with a global-edge softmax. The \textbf{AC} configuration
adds an objective that makes the encoder \emph{fleet-aware at the representation level}: a head
$\phi_{\mathrm{cnt}}$ predicts the number of vehicles used from the mean-pooled customer embedding
$\bar h=\tfrac1N\sum_{i=1}^{N}h_i$. Writing $\hat m=\phi_{\mathrm{cnt}}(\bar h)$ for the prediction and
$m^{\star}=\sum_{k=1}^{M}\mathbf{1}[\sum_{i,j}\mathbf{Y}_{k,i,j}>0]$ for the number of non-empty routes
in the reference plan, the training objective is
\begin{equation}
\label{eq:vcount}
\mathcal{L}\;=\;\ell(\mathbf{Y},\hat{\mathbf{Y}})\;+\;\lambda_{\mathrm{cnt}}\,(\hat m-m^{\star})^{2},
\qquad \lambda_{\mathrm{cnt}}=0.1 .
\end{equation} The auxiliary complements the structural fleet prior the softassign
head imposes at the output; as Sec.~\ref{sec:analysis} shows, it tightens \emph{construction-time}
feasibility while leaving the budget-matched cost essentially unchanged.

\paragraph{Decoders (shared across methods)}
A predicted tensor $\hat{\mathbf{Y}}$ is turned into a discrete plan by a decoder applied identically
to every heatmap-producing method, which is what makes the cross-method comparison controlled. The
greedy \emph{transition-and-repair} decoder \emph{inherited from PIM}~\cite{thyssens2022supervised}
walks each vehicle from the depot, at every step committing to the most probable successor under
capacity masking, and then \emph{repairs} the plan, reinserting any customer left unserved into its
cheapest feasible position, so that all customers are served within the fleet bound $M$. \fpin{} adds
the best-of-$K$ sampling decoder defined next; an assignment decoder is also included in the decoder
ablation (Sec.~\ref{sec:analysis}). Sampling is a standard NCO mechanism, not a contribution of this
work~\cite{kool2018attention,kwon2020pomo,ye2023deepaco,ye2024glop}.

\paragraph{Best-of-$K$ sampling decoder}
Rather than commit to the greedy mode, this decoder treats the predicted per-vehicle adjacency as a
generative model over plans and searches it by parallel sampling. The $M$ vehicles are decoded
sequentially; a rollout is a Markov process whose state $s=(k,i,\mathcal{S},q)$ records the active
vehicle $k$, its current node $i$, the set $\mathcal{S}$ of already-served customers, and the
vehicle's residual capacity $q$. From state $s$ the next node is drawn from the masked, renormalized
successor distribution
\begin{equation}
p(j\mid s)=\frac{\hat{Y}_{k,i,j}\,m_j(s)}{\sum_{j'=0}^{n}\hat{Y}_{k,i,j'}\,m_{j'}(s)},
\label{eq:sample-step}
\end{equation}
with binary mask $m_j(s)=\mathbb{1}[j\notin\mathcal{S}]\,\mathbb{1}[d_j\le q]$,
which admits only unserved customers whose demand $d_j$ fits the residual capacity; when no customer
is admissible the vehicle returns to the depot (a forced, probability-one transition) and decoding
advances to vehicle $k{+}1$. A rollout terminates once all $M$ vehicles are closed and yields a plan
$\pi$ whose density factorizes over its stochastic state--decision pairs $(s_t,j_t)$ as
$P_{\hat{\mathbf{Y}}}(\pi)=\prod_t p(j_t\mid s_t)$. The decoder draws $K$ i.i.d.\ plans
$\pi^{(1)},\dots,\pi^{(K)}\sim P_{\hat{\mathbf{Y}}}$ and returns the lowest-cost \emph{feasible} draw,
\begin{equation}
\pi^\star_K=\operatorname*{arg\,min}_{\pi\,\in\,\{\pi^{(k)}\}_{k=1}^{K}\cap\,\mathcal{F}}\costv(\pi),
\label{eq:best-of-k}
\end{equation}
where $\mathcal{F}=\{\pi:\text{every customer is served}\}$ is the feasible set (at most $M$ routes
holds by construction), with the convention $\costv(\pi^\star_K):=+\infty$ when no draw is feasible.
Since the feasible draws under $K$ samples are a subset of those under $K{+}1$,
$\costv(\pi^\star_K)$ is non-increasing in $K$ pathwise, hence $\mathbb{E}[\costv(\pi^\star_K)]$ is
non-increasing; and a feasible solution is obtained once any single draw lies in $\mathcal{F}$, which
happens with probability $1-(1-p)^{K}$ for $p=P_{\hat{\mathbf{Y}}}(\mathcal{F})>0$. All $K$ rollouts
across a batch run as masked tensor operations on the GPU, so wall-clock is dominated by the single
heatmap forward pass (Table~\ref{tab:fcvrp_multi_m}); we use $K{=}512$ throughout, a choice
Table~\ref{tab:k_sweep} locates at the knee of the cost-vs-$K$ curve.

\section{Experimental Evaluation}\label{sec:exp}
\subsection{Setup}
We evaluate on uniform FC-CVRP instances at $N\in\{20,50,60,100\}$ across a range of
fleet settings, with $c_v\in\{35,50,80\}$ for $Q\in\{30,40,50\}$.%
\footnote{Code, trained checkpoints, and the evaluation harness will be made available at
\url{\CODEURL}.}
Each $(N,M)$ cell uses its own model, trained on $100$k instances and validated on a held-out set of
$512$; evaluation uses $1000$ held-out test instances per cell. Coordinates are drawn uniformly in the unit square and demands normalized by capacity $Q$; test
instances are rejection-sampled to admit a feasible solution within $M$, so reported violations
reflect \emph{method} behavior, not instance infeasibility. Each $(N,M)$ cell is sampled against its
own bound, so two cells at the same $N$ are \emph{different} instance sets and their \costv{} values
are not comparable across $M$: the $N{=}20,M{=}4$ set carries a mean total demand of $3.30$ vehicle
loads against $2.80$ for $M{=}3$, hence needs more vehicles and reports a higher \costv{} despite the
looser bound. All methods use the same evaluator
(\costv{}, fleet violation $=$\% of instances using $>M$ vehicles, feasibility, runtime); table
entries are test-set means. Each configuration is trained once under a single seed (point estimates,
not per-seed error bars). Training uses A100 GPUs; evaluation a single commodity GPU ($\sim$12\,GB).
Supervised targets and the HGS
reference are produced with HGS-CVRP~\cite{vidal2012hybrid}. Crucially, learned and classical
methods are compared at a \emph{matched per-instance time budget} rather than at the open-ended
budgets classical solvers are usually granted, following the fair-evaluation protocol for neural
routing solvers~\cite{thyssens2023routingarena,accorsi2022guidelines}. We report results at a
matched $8$\,s per-instance wall-clock budget, applied identically to classical and learned
methods (a shorter low-latency $2$\,s variant is released with the code). The $8$\,s
budget grants the local-search and metaheuristic baselines (HGS, OR-Tools, LKH) ample
room to exploit their anytime improvement, testing whether the supervised models' parity persists as
the solvers are given more time. Modern-NCO baselines are run via the routing-arena harness on the
same test sets; the budget under which each table or figure is computed is stated in its caption.

\paragraph{Training and hyperparameter selection}
Our \fpin{} variants (AB, AC) are trained to imitate HGS reference plans under the
permutation-invariant loss with Adam
(learning rate $10^{-4}$, weight decay $2\times10^{-4}$, gradient clipping $1.0$), batch size $32$,
for up to $200$ epochs over the $100$k training instances, with early stopping on the held-out
validation set of $512$ instances; the shared backbone uses $L{=}9$ layers at dimension $256$. We deliberately do \emph{not} run a
per-cell hyperparameter search: optimizer and architecture settings carry over from
PIM~\cite{thyssens2022supervised} where applicable and are otherwise left at standard defaults, so
cross-method differences are not confounded by uneven tuning, and the ablations of
Sec.~\ref{sec:decode-matched} and~\ref{sec:variants} double as a sensitivity analysis over the
components we vary. The PIM baseline is \emph{not} retrained: we evaluate the original published
checkpoints, which reproduce the reported metrics (Sec.~\ref{sec:models}).

\paragraph{Objective and comparison protocol}
All solvers operate under the same hard fleet bound: HGS, OR-Tools, and the supervised models alike
receive the vehicle limit $M$ as a constraint, and none is given an objective that explicitly
minimizes the number of vehicles. The two classical solvers minimize total route length subject to
using at most $M$ vehicles; the supervised models are trained to imitate HGS reference solutions
generated under the identical bound, and therefore inherit route-length minimization as their
learning target rather than optimizing \costv{} directly. \costv{} is consequently applied uniformly
as an \emph{evaluation} metric and is not the training or search objective of any method, which keeps
the comparison symmetric across learned and classical solvers. Two consequences follow. Under greedy decoding
the learned heatmap already reproduces HGS-quality plans, which for a model trained to imitate HGS is
the success criterion of imitation rather than a surprise; best-of-$K$ sampling then adds a light,
\costv{}-aware search over that imitation distribution which the single-pass distance-minimizing
solvers do not perform, occasionally attaining a lower \costv{} than HGS itself.

\paragraph{Classical baselines and how the bound is enforced}
HGS-CVRP~\cite{vidal2012hybrid} runs with its fleet size fixed to $M$. The OR-Tools~\cite{ortools}
baseline is not the library's stock unbounded-fleet example: we instantiate the routing model with
exactly $M$ vehicles and a capacity dimension of $Q$, take \texttt{PATH\_CHEAPEST\_ARC} as the
first-solution strategy, and run guided local search until the budget expires. Fixing the vehicle
count at model-construction time is what makes the bound hard, as the model cannot open an
$(M{+}1)$-st route. LKH~\cite{helsgaun2017extension} is the one baseline whose bound is \emph{not}
enforced: its CVRP interface exposes no hard cap on the number of routes, so it runs as a pure
distance minimizer with a free vehicle count. We therefore report LKH as a distance-oriented ceiling
rather than a feasible FC-CVRP solver, and read its violations (up to $54.6\%$) as a property of the
unconstrained formulation, not a tuning failure.

\subsection{Main results}
Table~\ref{tab:fcvrp_multi_m} reports \costv{} and fleet violation across sizes and both a
tighter and a looser fleet setting; Table~\ref{tab:vrp60_case_study} gives the VRP60 case study
across fleet limits. The pattern is consistent and is the empirical core of our argument:
\begin{itemize}
\item \textbf{At a matched budget, the gap to the engineered solvers is essentially closed.} With
best-of-$K$ sampling the supervised models are on par with OR-Tools and within a fraction of a percent
of HGS on \costv{}, at $0\%$ fleet violation, and at the looser VRP20 ($M{=}4$) setting they are
lower than both classical references (e.g.\ $139.5$ vs.\ OR-Tools $140.5$, HGS $142.3$). The familiar
``the solver wins'' picture holds only when the solver is granted an open-ended budget; under a matched
per-instance budget the learned models draw level on this constrained problem.
\item \textbf{Generalist neural methods collapse on the fleet constraint.} Autoregressive
constructors built for unbounded-fleet routing (AM, POMO, PARCO) violate the fleet on $50$--$100\%$
of instances at the tighter settings, because nothing in their formulation respects a vehicle
budget. Even LKH, tuned for distance, violates $39\%$ at $N{=}20,M{=}3$.
\item \textbf{Specialized, fleet-aware construction is the right learned tool.} Fleet-aware
supervised construction (PIM and \fpin{}) is best on \emph{both} cost and feasibility among learned
methods at essentially every cell (boldface), cutting violations by $2$--$5\times$ relative to
generalist NCO while staying competitive in \costv{}, at sub-second inference and with guaranteed
served plans. PIM and \fpin{} are within noise of each other, consistent with the decoder-bound
analysis in Sec.~\ref{sec:analysis}.
\end{itemize}
This is the sense in which the constrained regime is the opportunity: it is where a specialized
neural method clearly separates from the generalist ones and, under a matched budget, draws close to
the engineered solver.

\begin{table}[t]
\centering
\caption{Main results across fleet settings at a matched $8$\,s budget; per VRP size: \costv{}, fleet
violation V\%, and \emph{per-instance} runtime $t$ (s). Best learned method per cell in \textbf{bold};
$^{\dagger}$ = cross-fleet transfer. No superscript = greedy, $^{s}$ = sampling, $^{\mathrm{LS}}$ =
$+$local search, $^{s,\mathrm{LS}}$ = sampling$+$LS. $t$ is neural inference for construction/sampling
rows and the $8$\,s budget for $^{\mathrm{LS}}$ rows and the solvers. ``--'' = unavailable.}
\label{tab:fcvrp_multi_m}
\setlength{\tabcolsep}{2pt}
\resizebox{\columnwidth}{!}{%
\begin{tabular}{l rrr rrr rrr}
\toprule
& \multicolumn{3}{c}{VRP20 ($M{=}3$)} & \multicolumn{3}{c}{VRP50 ($M{=}6$)} & \multicolumn{3}{c}{VRP100 ($M{=}9$)} \\
\cmidrule(lr){2-4}\cmidrule(lr){5-7}\cmidrule(lr){8-10}
Method & \costv{} & V\% & t & \costv{} & V\% & t & \costv{} & V\% & t \\
\midrule
HGS & 110.56 & 0 & 8 & 309.46 & 0 & 8 & 734.25 & 0 & 8 \\
LKH & 124.35 & 39.3 & 0.1 & 315.53 & 12.1 & 1.7 & 778.19 & 54.6 & 3.9 \\
OR-Tools & 110.62 & 0 & 8 & 310.06 & 0 & 8 & 735.72 & 0 & 8 \\
\midrule
AM & 128.64 & 50.0 & 0.02 & 333.63 & 46.7 & 0.06 & 799.23 & 77.5 & 0.18 \\
AM\textsuperscript{s} & 142.01 & 83.6 & 0.02 & 365.57 & 93.7 & 0.06 & 887.31 & 100 & 0.18 \\
BQ & 121.47 & 30.8 & 0.09 & 327.74 & 35.7 & 0.25 & 771.85 & 46.4 & 0.58 \\
POMO & 157.97 & 88.3 & 0.02 & 333.83 & 46.5 & 0.03 & 780.59 & 56.0 & 0.06 \\
PARCO & 145.10 & 100 & 0.02 & 461.06 & 100 & 0.07 & 894.18 & 100 & 0.12 \\
DeepACO & 182.66 & 0.1 & --- & -- & -- & --- & 844.70 & 86.2 & 0.74 \\
GLOP & 141.32 & 86.0 & 0.10 & 361.36 & 99.1 & 0.11 & 819.90 & 100 & 0.12 \\
\midrule
PIM\textsuperscript{$\dagger$} & 114.60 & 0.7 & 0.02 & 313.09 & 1.1 & 0.03 & 743.11 & 0 & 0.09 \\
PIM\textsuperscript{$\dagger$,LS} & 110.68 & 0 & 8 & 310.33 & 0.8 & 8 & 735.93 & 0 & 8 \\
\fpin{}\textsubscript{AB} & 114.60 & 9.8 & 0.02 & 313.63 & 3.8 & 0.03 & 749.71 & 0 & 0.09 \\
\fpin{}\textsubscript{AB}\textsuperscript{s} & 110.77 & 0 & 0.01 & 311.05 & 0 & 0.01 & 738.12 & 0 & 0.02 \\
\fpin{}\textsubscript{AB}\textsuperscript{LS} & \textbf{110.66} & 0 & 8 & \textbf{310.18} & 0 & 8 & 736.81 & 0 & 8 \\
\fpin{}\textsubscript{AB}\textsuperscript{s,LS} & 110.73 & 0 & 8 & 310.28 & 0 & 8 & 736.04 & 0 & 8 \\
\fpin{}\textsubscript{AC} & 113.00 & 0.4 & 0.02 & 319.77 & 0 & 0.03 & 745.20 & 0 & 0.09 \\
\fpin{}\textsubscript{AC}\textsuperscript{s} & 111.33 & 0 & 0.01 & 312.64 & 0 & 0.01 & 738.18 & 0 & 0.02 \\
\fpin{}\textsubscript{AC}\textsuperscript{LS} & 110.91 & 0 & 8 & 310.89 & 0 & 8 & 736.45 & 0 & 8 \\
\fpin{}\textsubscript{AC}\textsuperscript{s,LS} & 110.86 & 0 & 8 & 310.43 & 0 & 8 & \textbf{735.99} & 0 & 8 \\
\midrule
& \multicolumn{3}{c}{VRP20 ($M{=}4$)} & \multicolumn{3}{c}{VRP50 ($M{=}7$)} & \multicolumn{3}{c}{VRP100 ($M{=}10$)} \\
\cmidrule(lr){2-4}\cmidrule(lr){5-7}\cmidrule(lr){8-10}
Method & \costv{} & V\% & t & \costv{} & V\% & t & \costv{} & V\% & t \\
\midrule
HGS & 142.25 & 0 & 8 & 345.18 & 0 & 8 & 811.62 & 0 & 8 \\
LKH & 145.03 & 7.7 & 0.1 & 347.11 & 2.8 & 1.7 & 839.57 & 32.4 & 3.9 \\
OR-Tools & 140.46 & 0 & 8 & 346.40 & 0 & 8 & 812.43 & 0 & 8 \\
\midrule
AM & 149.19 & 15.9 & 0.02 & 358.75 & 12.5 & 0.06 & 858.81 & 52.2 & 0.18 \\
AM\textsuperscript{s} & 162.34 & 47.6 & 0.02 & 390.54 & 57.6 & 0.06 & 951.05 & 98.9 & 0.18 \\
BQ & 143.73 & 6.5 & 0.09 & 352.40 & 6.0 & 0.25 & 834.42 & 25.8 & 0.58 \\
POMO & 174.70 & 58.5 & 0.02 & 360.34 & 16.3 & 0.03 & 841.93 & 34.8 & 0.06 \\
PARCO & 147.40 & 0 & 0.02 & 411.49 & 100 & 0.07 & 1298.3 & 100 & 0.12 \\
DeepACO & -- & -- & --- & -- & -- & --- & 915.51 & 80.1 & 0.74 \\
GLOP & 163.64 & 50.5 & 0.10 & 395.79 & 67.2 & 0.11 & 898.45 & 95.0 & 0.12 \\
\midrule
PIM & 149.25 & 0.4 & 0.02 & 356.57 & 0.8 & 0.03 & 823.21 & 0 & 0.09 \\
PIM\textsuperscript{LS} & 140.36 & 0.2 & 8 & 347.17 & 0.7 & 8 & 814.16 & 0 & 8 \\
\fpin{}\textsubscript{AB} & 144.23 & 3.0 & 0.02 & 359.34 & 0 & 0.03 & 830.43 & 0.6 & 0.09 \\
\fpin{}\textsubscript{AB}\textsuperscript{s} & \textbf{139.48} & 0 & 0.01 & \textbf{346.15} & 0 & 0.01 & 815.07 & 0 & 0.02 \\
\fpin{}\textsubscript{AB}\textsuperscript{LS} & 140.57 & 0 & 8 & 347.72 & 0 & 8 & 813.24 & 0 & 8 \\
\fpin{}\textsubscript{AB}\textsuperscript{s,LS} & 139.48 & 0 & 8 & 346.15 & 0 & 8 & \textbf{812.93} & 0 & 8 \\
\fpin{}\textsubscript{AC} & 147.72 & 0.3 & 0.02 & 366.30 & 0 & 0.03 & 827.06 & 0.8 & 0.09 \\
\fpin{}\textsubscript{AC}\textsuperscript{s} & 139.85 & 0 & 0.01 & 347.83 & 0 & 0.01 & 815.19 & 0 & 0.02 \\
\fpin{}\textsubscript{AC}\textsuperscript{LS} & 140.24 & 0 & 8 & 347.60 & 0 & 8 & 812.97 & 0 & 8 \\
\fpin{}\textsubscript{AC}\textsuperscript{s,LS} & 139.85 & 0 & 8 & 346.93 & 0 & 8 & 812.97 & 0 & 8 \\
\bottomrule
\end{tabular}}
\end{table}
\begin{table*}[ht!]
\centering
\footnotesize
\setlength{\tabcolsep}{2.2pt}
\caption{Case study on uniform VRP60 across fleet limits ($130$ test instances; all methods at a matched $8$\,s per-instance budget; superscripts: $s$=sampling ($K{=}512$), $+$LS=OR-Tools local search, $s{+}$LS=sampling$+$LS). HGS and LKH are classical reference solvers; boldface highlights the best learned method in each metric column. Genuine PIM is omitted (no native VRP60 checkpoint). PIM+ denotes the AC (vehicle-count-auxiliary) variant. \#Veh is the mean number of vehicles actually used: at the loose $M{=}9$ PIM+ uses $<M$ (it respects the bound rather than filling it).}
\label{tab:vrp60_case_study}
\begin{tabular}{lccc ccc ccc}
\toprule
& \multicolumn{3}{c}{VRP60 ($M=6$)} & \multicolumn{3}{c}{VRP60 ($M=7$)} & \multicolumn{3}{c}{VRP60 ($M=9$)} \\
\cmidrule(lr){2-4}\cmidrule(lr){5-7}\cmidrule(lr){8-10}
Method & Cost$_v$ $\downarrow$ & \#Veh $\downarrow$ & Viol.\% $\downarrow$ & Cost$_v$ $\downarrow$ & \#Veh $\downarrow$ & Viol.\% $\downarrow$ & Cost$_v$ $\downarrow$ & \#Veh $\downarrow$ & Viol.\% $\downarrow$ \\
\midrule
HGS & 310.41 & 6.00 & 0 & 360.13 & 6.98 & 0 & 411.94 & 8.00 & 0 \\
LKH & 322.75 & 6.25 & 24.62 & 369.02 & 7.16 & 17.69 & 415.83 & 8.08 & 0 \\
OR-Tools & 311.23 & 6.00 & 0 & 361.20 & 6.99 & 0 & 414.56 & 8.04 & 0 \\
\midrule
AM & 340.00 & 6.58 & 57.69 & 390.86 & 7.58 & 58.46 & 424.96 & 8.25 & 0.77 \\
BQ & 337.29 & 6.53 & 53.08 & 380.07 & 7.38 & 38.46 & 422.69 & 8.21 & 1.54 \\
POMO & 341.66 & 6.62 & 60.77 & 385.56 & 7.48 & 46.92 & 425.45 & 8.26 & 1.54 \\
PARCO & 412.91 & 8.00 & 100 & 513.28 & 10.00 & 100 & 466.16 & 9.00 & \textbf{0} \\
GLOP & 362.64 & 7.00 & 100 & 413.43 & 8.01 & 99.23 & 462.23 & 8.96 & 13.08 \\
\midrule
PIM+ (AC,s) & 312.46 & \textbf{6.00} & \textbf{0} & 362.14 & \textbf{6.99} & \textbf{0} & \textbf{412.50} & \textbf{7.96} & \textbf{0} \\
PIM+ (AC,+LS) & \textbf{311.68} & \textbf{6.00} & \textbf{0} & \textbf{361.48} & \textbf{6.99} & \textbf{0} & 417.79 & 8.10 & \textbf{0} \\
PIM+ (AC,s+LS) & 311.72 & \textbf{6.00} & \textbf{0} & 361.62 & \textbf{6.99} & \textbf{0} & 412.50 & 7.96 & \textbf{0} \\
\bottomrule
\end{tabular}
\end{table*}

\subsection{Decode-matched analysis: architecture vs.\ cost}\label{sec:decode-matched}
Holding the decoder fixed, we vary the supervised architecture across radical ablations:
removing the attention encoder, the graph encoder, the permutation-invariant body, the
vehicle-identity embedding, and sweeping the softassign normalization. The entire spread in
decoded \costv{} is under $2\%$ (Table~\ref{tab:ablation}). Strikingly, \emph{validation
likelihood is anti-correlated with decoded cost}: the best-likelihood variant (\texttt{no-attn})
is the worst on \costv{}, and the worst-likelihood variant (\texttt{no-vehID}) is second-best
(Table~\ref{tab:ablation}). Selecting models or
architectures by likelihood, the field's default, therefore points the wrong way for this
objective, which is why we evaluate every method through the same decoder and the same cost.

\begin{table}[t]
\centering
\caption{Decode-matched ablation at $N{=}20,M{=}3$ (one-knob changes to the supervised model,
all decoded by the shared transition-and-repair decoder). \costv{} and fleet violation are the
true objective; \textit{val} is validation likelihood. The spread in \costv{} is $<2\%$, and
\textit{val} is \emph{anti-correlated} with \costv{} (Spearman $\rho{=}{-}0.76$, $p{=}0.01$): the best-\textit{val} row (\texttt{no-attn})
is worst on cost; the worst-\textit{val} row (\texttt{no-vehID}) is second-best.}
\label{tab:ablation}
\small
\begin{tabular}{lccc}
\toprule
variant (one-knob change) & \costv{}\,$\downarrow$ & fleet viol.\ \%\,$\downarrow$ & val\,(NLL) \\
\midrule
softassign $3\!\to\!10$     & \textbf{113.71} & \textbf{7.3} & 1.259 \\
$-$ vehicle-ID embedding    & 113.86 & 7.7 & 1.270 \\
$-$ extra demand weighting  & 114.38 & 9.3 & 1.232 \\
base (\fpin{})              & 114.55 & 9.7 & 1.223 \\
old bilinear head           & 114.55 & 9.7 & 1.194 \\
$-$ perm-inv body           & 114.79 & 10.3 & 1.216 \\
softassign $3\!\to\!30$     & 114.97 & 11.0 & 1.201 \\
$-$ graph encoder           & 115.15 & 11.3 & 1.231 \\
softassign $3\!\to\!90$     & 115.28 & 12.0 & 1.196 \\
$-$ attention encoder       & 115.38 & 12.3 & \textbf{1.138} \\
\bottomrule
\end{tabular}
\end{table}

\subsection{Fleet tightness and feasibility}
The tighter-vs-looser columns of Table~\ref{tab:fcvrp_multi_m} already show the trade-off: as the
fleet tightens, generalist neural constructors' fleet-violation rates rise sharply (to $50$--$100\%$),
while fleet-aware supervised construction degrades gracefully and classical HGS stays at $0\%$. All
reported test instances are feasible at their $M$ by construction (rejection-sampled), so violations
reflect \emph{method behavior}, not inherent infeasibility. The cost-side counterpart of this sweep,
which confirms that \fpin{}'s feasibility advantage at tight fleets carries no \costv{} penalty, is
released with the code.
\begin{figure}[t]\centering
  \includegraphics[width=\columnwidth]{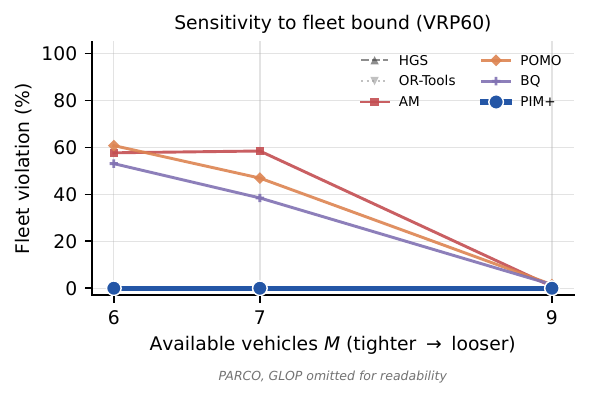}
  \caption{Fleet violation as the fleet tightens on uniform FC-CVRP60 (test set of $130$ instances,
  matched $8$\,s per-instance budget). PIM+ is the AC variant decoded by sampling ($K{=}512$) $+$
  OR-Tools local search; NCO baselines use their default decoding at the same budget. Generalist
  constructors' violation rises sharply as $M$ tightens, while PIM+ stays at $0\%$. PARCO and GLOP are
  omitted for readability (violation $\approx 100\%$ at tight $M$).}
  \label{fig:tightness_viol}
\end{figure}

\begin{figure}[t]\centering
  \includegraphics[width=\columnwidth]{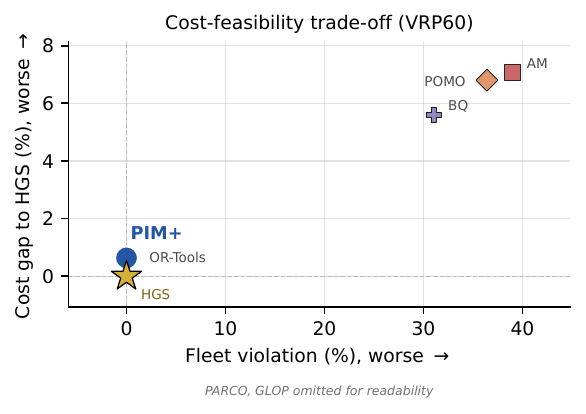}
  \caption{Cost-feasibility trade-off on uniform FC-CVRP60 (test set of $130$ instances, matched
  $8$\,s per-instance budget, averaged over $M\in\{6,7,9\}$): cost gap to HGS (\%) vs.\ fleet
  violation (\%); the origin (HGS) is the ideal. PIM+ (AC variant, sampling$+$LS decoding) is the only
  learned method at the feasible, near-optimal corner, while generalist NCO methods are pushed far
  right by fleet violations. PARCO, GLOP omitted for readability.}
  \label{fig:pareto}
\end{figure}

\subsection{Decoding variants and post-processing}
Tables~\ref{tab:fcvrp_multi_m} and~\ref{tab:variants} report the decoding variants (greedy
construction, best-of-$K$ sampling) and OR-Tools local-search post-processing directly, in the
$^{s}$, $^{\mathrm{LS}}$, and $^{s,\mathrm{LS}}$ rows, with a shorter-budget ($2$\,s) variant released
with the code. The conclusion matches Sec.~\ref{sec:decode-matched}: the decoder, not the
heatmap architecture, governs cost.

\paragraph{Local-search post-processing}
The $^{\mathrm{LS}}$ rows apply OR-Tools as a \emph{warm-started} re-optimizer, not as a solver run
from scratch: the decoded plan becomes the routing model's initial assignment, which guided local
search then improves for the remaining budget. The re-optimization is capped at $M$ vehicles, and
never above the route count of the plan it is seeded with, so it can shorten or empty a route but
never open a new one, and a plan that enters feasible leaves feasible. Only an unreadable assignment
triggers a fall-back to solving from scratch. The identical procedure and budget are applied to every
heatmap method, which keeps the $^{\mathrm{LS}}$ comparison controlled.

\paragraph{How much does the sampling budget buy?}
Table~\ref{tab:k_sweep} sweeps $K$ over three decades, decoding one heatmap forward pass at every $K$
under a common seed. Three readings follow. First, the result is not bought by the sampling budget: a
\emph{single} stochastic rollout ($K{=}1$) already recovers $62$--$71\%$ of sampling's total gain over
greedy construction ($114.60\!\to\!112.23$ of $110.77$ at $N{=}20$; $749.71\!\to\!741.48$ of $738.11$ at
$N{=}100$), so it is the learned distribution, not the search over it, that carries the performance.
Second, returns diminish geometrically: \costv{} falls by $1.3\%$ from $K{=}1$ to $K{=}512$ at
$N{=}20$ but by $0.03\%$ over the final doubling to $K{=}1024$, placing $K{=}512$ at the knee. Third,
feasibility saturates well before cost: solved instances reach $100\%$ by $K{=}16$--$64$, so the $0\%$
violation of Table~\ref{tab:fcvrp_multi_m} does not rest on a large budget. Runtime scales benignly,
as all $K$ rollouts run as batched masked tensor operations: per-instance inference stays dominated
by the heatmap forward pass up to $K\approx256$ and reaches $17$\,ms at $N{=}100,K{=}512$, over
$400\times$ inside the $8$\,s budget granted to the classical solvers.

\begin{table}[t]
\centering
\caption{Best-of-$K$ sampling sweep for \fpin{}\textsubscript{AB} (same checkpoints and test sets as Table~\ref{tab:fcvrp_multi_m}; one heatmap forward pass, decoded at every $K$ with a common seed). ``solved'' is the share of instances for which at least one of the $K$ draws serves all customers; fleet violation is $0\%$ at every $K$, since a draw never walks more than $M$ vehicles. $t$ is total per-instance inference (heatmap $+$ sampling).}
\label{tab:k_sweep}
\setlength{\tabcolsep}{2.5pt}
\resizebox{\columnwidth}{!}{%
\begin{tabular}{r rrr rrr rrr}
\toprule
& \multicolumn{3}{c}{VRP20 ($M{=}3$)} & \multicolumn{3}{c}{VRP50 ($M{=}7$)} & \multicolumn{3}{c}{VRP100 ($M{=}9$)} \\
\cmidrule(lr){2-4}\cmidrule(lr){5-7}\cmidrule(lr){8-10}
$K$ & \costv{} & solved\% & $t$\,(ms) & \costv{} & solved\% & $t$\,(ms) & \costv{} & solved\% & $t$\,(ms) \\
\midrule
1 & 112.23 & 90.7 & 0.9 & 350.04 & 98.1 & 3.6 & 741.48 & 94.9 & 13.1 \\
16 & 111.23 & 99.9 & 0.9 & 347.29 & 99.9 & 3.7 & 739.41 & 100.0 & 13.3 \\
64 & 110.98 & 100.0 & 0.9 & 346.77 & 100.0 & 3.8 & 738.81 & 100.0 & 13.5 \\
512 & 110.77 & 100.0 & 1.1 & 346.14 & 100.0 & 4.9 & 738.11 & 100.0 & 17.0 \\
1024 & 110.74 & 100.0 & 1.3 & 345.98 & 100.0 & 6.1 & 737.92 & 100.0 & 20.9 \\
\bottomrule
\end{tabular}}
\end{table}

\subsection{Ablation: supervised model variants}\label{sec:variants}
Holding the attention backbone, the shared decoder, and the evaluation budget fixed, the two
configurations (AB, AC) of Sec.~\ref{sec:models} are statistically indistinguishable on budget-matched
\costv{} (e.g.\ $110.8$--$111.3$ at $N{=}20,M{=}3$ and $735.9$--$736.0$ at $N{=}100,M{=}9$, all at
$0\%$ violation; Table~\ref{tab:variants}). The variants' measurable effect is on
\emph{construction-time} feasibility, not cost: the vehicle-count auxiliary (AC) cuts raw
greedy-repair fleet violation from $9.8\%$ (AB) to $0.4\%$ at $N{=}20,M{=}3$, so the
encoder becomes fleet-aware before any decoding.

\begin{table}[t]
\centering
\caption{PIM model variants at $N{=}20,M{=}3$ under the shared decoder: raw greedy$+$repair
construction vs.\ best-of-$K$ sampling. Sampling collapses the PIM+ variants onto a common \costv{}
(AB/AC tie, both improving on the PIM baseline), while the vehicle-count auxiliary (AC) sharply
tightens \emph{construction-time} feasibility (greedy violation $9.8\%\!\to\!0.4\%$).}
\label{tab:variants}
\small
\begin{tabular}{lcc}
\toprule
configuration & greedy$+$repair & sampling \\
 & \costv{}\,/\,viol\% & \costv{}\,/\,viol\% \\
\midrule
PIM (baseline)                       & $114.6$\,/\,$0.7$ & $113.9$\,/\,$0.0$ \\
\fpin{}\,(AB), softassign            & $114.6$\,/\,$9.8$ & $110.8$\,/\,$0.0$ \\
\fpin{}\,(AC), $+$\,veh.-count aux.\  & $113.0$\,/\,$0.4$ & $111.3$\,/\,$0.0$ \\
\bottomrule
\end{tabular}
\end{table}

\section{What Governs Routing Cost in Supervised Construction?}\label{sec:analysis}
The decode-matched ablation (Table~\ref{tab:ablation}) shows architecture barely moves decoded
cost while likelihood misleads. We corroborate this with two further controlled studies and a
numerical note that complement and stress-test the main results.

\paragraph{Heatmap-vs-decoder swap}
We cross supervised heatmaps with decoders on identical instances ($N{=}20,M{=}3$). The same
heatmap swings by $\sim$10 \costv{} points across decoders (static-affinity assignment
$\approx$124 / 32\% violation vs.\ transition-and-repair $\approx$115 / 11\%), whereas swapping
the \emph{heatmap source} under a fixed decoder changes \costv{} by less than one point
(\fpin{} vs.\ the PIM heatmap, both $\approx$114 under transition-and-repair). Adding
local-search post-processing collapses all heatmap sources to within $<1$ point ($\approx$110.8).
Distribution-aware decoding (sampling the successor distribution, best-of-$K$) likewise ties the
sources ($\approx$122 each at $K{=}64$). Across argmax, repair, sampling, and local search,
\emph{cost is decoder-bound and heatmap-source-invariant}; the architecture's measurable effect
is on \emph{feasibility}, not cost.

\paragraph{Where the encoder does help: controlled toy studies}
On brute-force-optimal small instances with a \emph{matched} assignment head, the attention
encoder produces sharper, better-calibrated assignments than permutation-invariant pooling
(Table~\ref{tab:toy}): $\sim$12\% lower per-customer assignment entropy and a $\sim$2$\times$
smaller decoded optimality gap at $N{=}6$. The representational advantage is real and
isolatable, yet it does not translate into a cost gap at the $N{=}20$--$100$ scale once a
capable decoder is applied, consistent with the swap result.

\begin{table}[t]
\centering
\caption{Controlled encoder study with a matched softassign head on brute-force-optimal
instances. Attention yields sharper assignments (lower entropy $H$) and a smaller decoded
\costv{} gap; the advantage does \emph{not} grow with scale.}
\label{tab:toy}
\small
\begin{tabular}{llcc}
\toprule
$N$ & encoder & $H_{\text{cust}}\,\downarrow$ & \costv{} gap \%\,$\downarrow$ \\
\midrule
6 & pooling + softassign   & 2.144 & 0.19 \\
6 & attention + softassign & \textbf{1.892} & \textbf{0.10} \\
\bottomrule
\end{tabular}
\end{table}

\paragraph{Numerical note}
At the sharp logit distributions attention encoders produce, the multiplicative softassign
normalization has gradients that diverge from the log-domain (Sinkhorn) form by orders of
magnitude; the log-domain variant is numerically stable and is what we use. This is a training
detail, not a cost lever: at scale it does not move decoded \costv{} (Table~\ref{tab:ablation}).

\section{Conclusion}
We set out to test a claim the routing-NCO literature rarely confronts: that learned methods
have more to offer as \emph{specialized} solvers for \emph{constrained} problems than as
general-purpose competitors to engineered metaheuristics. On the Fleet-Constrained CVRP, a
controlled, decode- and budget-matched comparison bears this out. Generalist neural constructors
\emph{collapse} on the vehicle budget (violations up to $100\%$), whereas fleet-aware supervised
construction (PIM, reproduced and benchmarked directly, together with our upgrade \fpin{}) holds
feasibility and, with an efficient sampling decoder, draws close to HGS and OR-Tools on \costv{}
once all methods are held to a \emph{comparable per-instance budget}. Edge-distribution learning,
the premise of global-prediction solvers and demonstrated almost entirely on the TSP, thus transfers
to a highly constrained, multi-route problem. A controlled analysis further clarifies how such
models should be built and judged: with the decoder fixed, intrinsic heatmap quality is largely
decoupled from routing cost and validation likelihood does not track the true objective.

We read this as encouraging: the position is not ``neural beats the solver'' but ``neural is the
right tool when the problem carries structure (here, a hard fleet bound) that generalist heuristics
and learners both handle poorly'', casting NCO as a specialist for constraint-rich routing rather
than a replacement for HGS or LKH~\cite{garmendia2024applicability,bengio2021machine}. 
\paragraph{Scope and limitations}
Four boundaries frame these results. \emph{(i)} Every configuration is trained once, under a single
seed, so all entries are point estimates; the conclusions rest on the large margins (feasibility gaps
of tens of percent, the $\sim$10-point decoder spread), not on the sub-point AB/AC differences, which
we report as indistinguishable rather than ranked. \emph{(ii)} Instances are synthetic and uniform
with $N\le100$: we vary fleet tightness rather than geography, and claim nothing about clustered or
field data. \emph{(iii)} Each $(N,M)$ cell trains its own model, so the bound is fixed at training
time rather than supplied at inference; the one cross-fleet transfer we report ($M{=}9$ to $M{=}10$
at $N{=}100$) works, but a single model spanning fleet sizes is not demonstrated. \emph{(iv)} The
sampling decoder selects on \costv{} whereas HGS and OR-Tools minimize distance, which is what lets
\fpin{} edge ahead at some cells, and which we flag as such throughout. Scaling to large industrial instances,
learning the decoder jointly with the representation, amortizing over $M$ in a single model, and
developing heatmap models that natively encode the CVRP's capacity and fleet constraints (still
largely absent, unlike TSP-focused diffusion solvers) are left to future work.

\section*{Acknowledgment}
This work was supported by the project ``Digitale Lehre Hub Niedersachsen - Emerging Tech
Lab'' (FKZ: \mbox{11-76251-3099/2024} (ZN4460)).

\bibliographystyle{IEEEtran}
\bibliography{refs}

\end{document}